\documentclass[letterpaper, 10 pt, conference]{ieeeconf}  

\IEEEoverridecommandlockouts                              

\usepackage{amsmath,amssymb,amsfonts}
\usepackage{algorithmic}
\usepackage{graphicx}
\usepackage{textcomp}
\usepackage{xcolor}
\usepackage{pdfpages}
\usepackage{caption}
\usepackage{booktabs}
\usepackage{subcaption}
\usepackage{array}
\usepackage[en-US]{datetime2}
\usepackage[linesnumbered]{algorithm2e}
\usepackage{fancyhdr}
\usepackage{lipsum}
\newcolumntype{P}[1]{>{\centering\arraybackslash}p{#1}}
\newcolumntype{M}[1]{>{\centering\arraybackslash}m{#1}}
\usepackage{multirow}
\usepackage{booktabs}
\usepackage{adjustbox}
\usepackage{cite}
\usepackage[top=0.75in, bottom=1.04in, left=0.75in, right=0.75in]{geometry}
\usepackage[colorlinks=true]{hyperref}
\title{\LARGE \bf
Toward Autonomous Navigation for Agriculture Robots in Orchard Farming
}

\author{Cong-Thanh Vu, Hsin-Chia Chen and Yen-Chen Liu
\thanks{* This work was supported in part by the National Science and Technology Council (NSTC), Taiwan, under Grant NSTC 112-2628-E-006-014-MY3 and NSTC 113-2221-E-006-164.}
\thanks{All authors are with the Department of Mechanical Engineering, National Cheng Kung University (NCKU), Tainan 70101, Taiwan. Email: {\href{mailto:vuthanh.cdt@gmail.com}{\texttt{vuthanh.cdt@gmail.com}}, \href{mailto:alex1999100954@gmail.com}{\texttt{alex1999100954@gmail.com}}, \href{mailto:yliu@mail.ncku.edu.tw}{\texttt{yliu@mail.ncku.edu.tw.}}}}
}

\begin{document}

\maketitle
\thispagestyle{empty}
\pagestyle{empty}

\begin{abstract}
The agricultural sector is increasingly embracing automation for key operations such as planting, harvesting, and pesticide spraying. However, the effectiveness of these systems often depends on specific environmental conditions. Navigating through orchards with automated systems using RTK-GNSS or row tracking can be challenging due to factors such as uneven crop distribution, environmental obstacles, and signal instability under tree canopies. In this study, we present the design and development of an autonomous agricultural robot intended to navigate orchards and assist with pesticide spraying tasks. We propose an innovative navigation framework that utilizes visual information from two stereo cameras to identify crops. The localization system integrates sensor fusion, combining RTK-GNSS, visual odometry, and IMU data for enhanced accuracy. Additionally, we introduce a novel hybrid controller based on the Dynamic Window Approach (DWA), enabling the robot to efficiently follow fruit tree rows even when positioning signals are disrupted or trees are not detectable in certain areas. This eliminates the need to switch between control modes such as row following or reference trajectory tracking. The proposed method has been implemented on ROS2 and validated through simulations in various complex environments. Furthermore, real-world experiments were conducted in actual fruit orchards, demonstrating the efficacy of the proposed system. The hardware and software modules are also detailed in this study.
\end{abstract}

\section{Introduction}
Nowadays, there has been a rapid surge in the consumption of natural and organic products, signaling a growing preference for sustainable practices worldwide \cite{ghazali2017health}. However, the indispensable use of pesticides in global agriculture to mitigate crop losses caused by insects and diseases presents a significant challenge. Pesticides, while effective, pose inherent risks to human health and the environment \cite{rogan2005health,pathak2022current}. Current methods of pesticide application, whether manual or mechanized, entail notable hazards to both health and the ecosystem \cite{berenstein2017automatic}. The utilization of automation solutions such as agricultural robots is increasingly prevalent in agriculture \cite{crocetti2023ard,ahmadi2022bonnbot,higuti2019under}. Emerging agricultural robotic technologies offer promising solutions for the precise and efficient distribution of pesticides, minimizing human exposure to harmful chemicals \cite{shapiro2009toward}. These advancements not only enhance the speed and accuracy of pesticide deployment but also alleviate reliance on labor and mitigate the labor shortage issues prevalent in agriculture \cite{adamides2017design}. By automating pesticide distribution processes, agricultural robots contribute to sustainable farming practices, fostering a safer and more environmentally conscious approach to pest management.
\begin{figure}[t]
\centering
\includegraphics[scale=0.57,page=1]{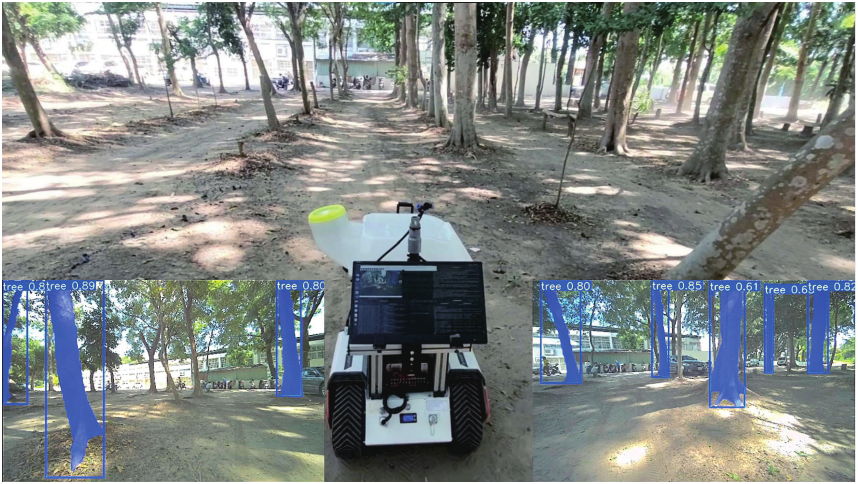}
\caption{Autonomous robot navigating through a fruit orchard with the integration of an RTK-GNSS sensor and two cameras on the left and right. Bottom-left: Tree detection by the left camera. Bottom-right: Tree detection by the right camera.}
\label{fig:describe_env}
\end{figure}

Autonomous platforms need to ensure accurate perception and localization to avoid causing damage to crops. This requires the use of multiple embedded sensors and sensor fusion techniques to extract environmental data and control the vehicle. A common solution for autonomous navigation in fields is currently using dual-frequency RTK-GNSS receivers with high accuracy to guide robots along pre-programmed paths \cite{tu2019robust,kayacan2018high}. However, GNSS, even with RTK corrections, does not perform well in obstructed environments, such as under-tree canopies as shown in Fig. \ref{fig:describe_env}. Therefore, autonomous navigation systems among crop rows encounter many issues. To overcome these challenges, numerous research \cite{ahmadi2022towards,ahmadi2020visual,bakken2021robot,le2020low} have explored the utilization of techniques for extracting and identifying crop-related information to navigate between crop rows using external sensors. These methods are designed to leverage the distinctive features present within crop rows. However, in dynamic environments with various types of vegetation, crop detection still remains inaccurate. Additionally, limited visibility due to uneven crop distribution contributes to inaccurate moving and misidentification of crop rows for navigation. Hence, relying solely on external sensory methods is insufficient to comprehensively address all challenges and is often limited to specific scenarios.

Additionally, in dynamic environments such as fruit orchards, obstacles frequently emerge during operations. These obstacles can disrupt autonomous movement and the precision of activities, particularly pesticide spraying. Therefore, in this study, we propose an automated navigation framework based on the Dynamic Window Approach (DWA) to assist pesticide-spraying robots in orchard fields and avoid obstacles \cite{fox1997dynamic}. This approach enables the robot to effectively track rows of fruit trees even when crop distribution is uneven and GNSS-RTK signals are intermittent, without the need to switch between controllers for navigation. The main contributions of our work include:
\begin{itemize}
    \item Introducing Agribot, a fully autonomous spraying platform compatible with ROS2.
    \item Unlike prior work, the novel navigation enables the robot to operate effectively under the canopy in orchards characterized by unevenly distributed crops, resulting in some areas missing trees, and influenced by GNSS-RTK signals without the need to switch controllers.
    \item Identification of multiple tree rows and spraying path planning to enhance the accuracy of pesticide spraying on crops.
    \item Deploying and evaluating the proposed method in both the Gazebo simulation environment and real-world farm, accounting for factors affecting navigation such as GNSS signal interference, uneven distribution of crops, and missing crops in certain locations. Comparative results with previous studies showcase the flexible navigation capabilities of the method.
\end{itemize}
The rest of the paper is structured as follows: Section \ref{sec:Related Work} reviews related works, followed by the presentation of the robot platform in Section \ref{sec:Platform}. The methodology employed in this study is outlined in Section \ref{sec:Methodology}. Section \ref{sec:Results} covers results and discussion, and Section \ref{sec:Conclusion} summarizes and suggests future directions.
\section{Related Work}\label{sec:Related Work}
The application of autonomous robots in agriculture brings numerous benefits and efficiencies by increasing crop productivity and reducing waste, as well as the risks associated with pesticides to both the environment and humans. An important factor is the ability to navigate accurately enabling robots to operate stably and effectively in the constantly changing agricultural environment, where the vegetation landscape is always evolving. One of the methods for robot navigation is providing predefined reference points, such as reference trajectory, for robots to track and perform automated tasks. This method is often used in robots equipped with high-precision sensors like RTK-GNSS, operating in open environments where GNSS signals are stable \cite{higuti2019under}. Therefore, the application of RTK-GNSS is widely used for autonomous navigation in agricultural robots \cite{wang2016autonomous, thuilot2001automatic}. The approach can achieve an accuracy up to 4 cm when GNSS operates in ideal conditions. However, the performance of these sensors can be compromised when GNSS signals are obstructed. Consequently, combining multiple sensor inputs from GNSS, Lidar, cameras, and encoders \cite{ bergerman2015robot, higuti2019under} to localize robots at the field site is a method used to enhance accuracy when GNSS data is unreliable due to environmental conditions in a short time.

Row-following navigation using sensors such as cameras or lidar is considered an effective method to address the issue of GNSS signal interference under tree canopies or for navigation without requiring pre-defined reference paths. In the study by Winterhalter et al. \cite{winterhalter2018crop}, they propose a crop detection method based on the Hough transform, enabling robust identification even in early growth stages when plants are very small. Nevertheless, the navigational capability based on recognition data remains unclear. In \cite{ahmadi2022towards,ahmadi2020visual,winterhalter2021localization}, a visual navigation method is proposed to track crop rows. This method only requires images from cameras for plant recognition without the need for explicit localization or maintaining on-site maps. Chengsong \cite{hu2022algorithm} also introduces a weed control platform based on dual cameras for precise weed detection and navigation. Another study \cite{le2020low} presents an automated motion planning framework for agricultural robots, allowing the robot to track rows without specific waypoint inputs. However, the reliance on pre-established maps for plant localization and identification may not be suitable for outdoor environments where crops vary continuously. Using lidar for crop localization based on stem characteristics without the need for prior map setup is discussed in \cite{jiang2023navigation}. While these studies address environments where plants are continuously distributed, in agricultural settings like fruit orchards where crops are unevenly distributed, such variations can lead to instability in plant recognition and detection during movement by using Lidar.

Combining data from global sensors to track the reference trajectory and utilizing row-following techniques proves advantageous in enhancing robot stability. In Ball et al.'s study \cite{ball2016vision}, they introduce an integrated system employing GPS, inertial sensors, and cameras. RTK-GNSS is utilized for global localization, enabling the robot to follow predetermined paths. Additionally, image-based crop tracking, supported by particle filtering, aids in predicting the robot position in instances of GNSS signal loss; however, it still has limitations when operating over extended periods. Gasparino et al. \cite{gasparino2023cropnav} propose an automated navigation framework capable of dynamically switching between various path reference sources, such as crop tracking, or global path tracking. Nevertheless, the challenge persists in requiring time to estimate predictive errors when switching between control schemes. Additionally, obstacle avoidance and navigation in environments with unevenly distributed crops remain unresolved issues.
\section{System Design}\label{sec:Platform}
\begin{figure*}[t]
\centering
\includegraphics[scale=0.53,page=1]{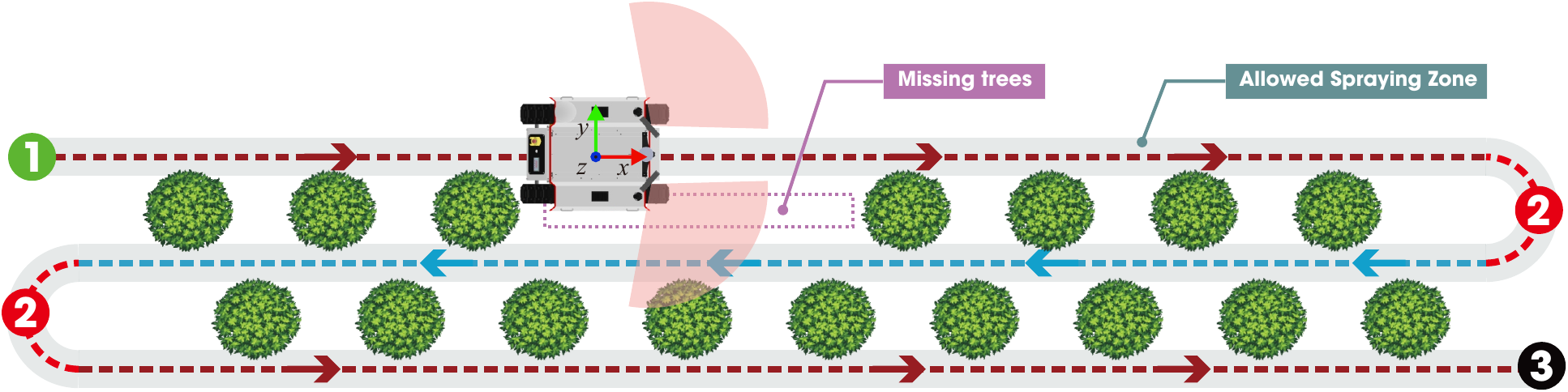}
\caption{A navigational diagram in the fruit orchard: The robot commences from position \textcircled{1}, navigates within the row of trees until it exits the row to transition to the next crop row \textcircled{2}, and finally reaches the endpoint \textcircled{3}. During navigation, the robot does not detect trees in certain areas indicated by the purple-shaded region and needs to navigate within the permitted spraying zone indicated by the gray-shaded region.}
\label{fig:scheme_navigation}
\end{figure*}
In this section, we present the task of pesticide spraying in the orchard to develop hardware and software for the experimental robot. Two stereo cameras, an RTK-GNSS receiver, a 3D Lidar, and an IMU are integrated into the robot. Algorithms are implemented on ROS2 Humble with an object detection framework based on YOLOv8.
\subsection{Spaying Task Description}
In fruit orchards, trees are often arranged in parallel rows. However, the distribution and alignment of these rows are typically uneven due to variations in growth processes and farm layouts. Additionally, the spacing between rows is often larger than the observation range of sensors. Therefore, we have installed two cameras on the robot (one on the left and another on the right) as illustrated in Fig. \ref{fig:scheme_navigation} to expand the robot's field of view during operation. To initiate the pesticide spraying process in the fruit orchard, the robot starts from a corner of the orchard \textcircled{1}, moves along the rows until reaching the end of the row \textcircled{2}, then adjusts its direction of movement and continues until completion \textcircled{3}. When navigating within the rows, the GNSS signal may be affected by tree canopies, and additionally, due to the uneven distribution and growth of crops, there may be positions without crops, affecting camera-based tracking. Furthermore, during pesticide spraying operations, precise navigation within the operational area is crucial for the robot to accurately spray pesticides onto the crops.
\subsection{Hardware Design}
\begin{figure*}[!t]
\begin{subfigure}[b]{0.29\textwidth}
\centering
\includegraphics[scale=0.59,page=1]{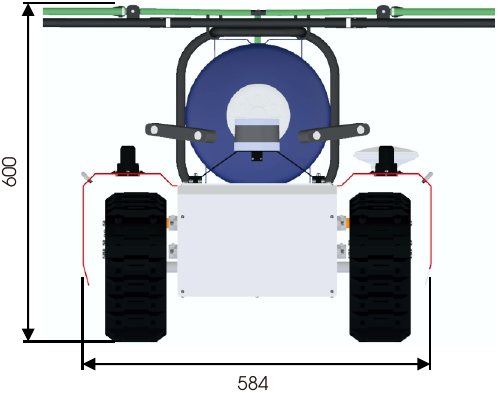}
\caption{}
\end{subfigure}
\begin{subfigure}[b]{0.3\textwidth}
\centering
\includegraphics[scale=0.59,page=1]{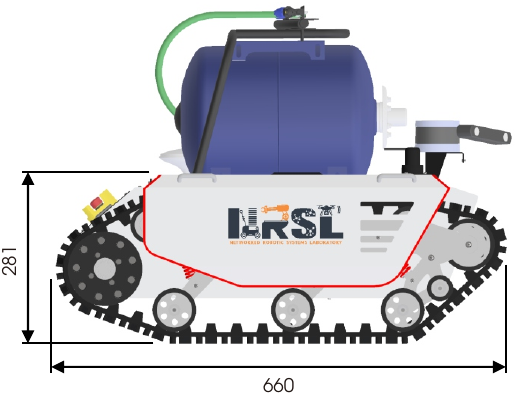}
\caption{}
\end{subfigure}
\begin{subfigure}[b]{0.4\textwidth}
\centering
\includegraphics[scale=0.59,page=1]{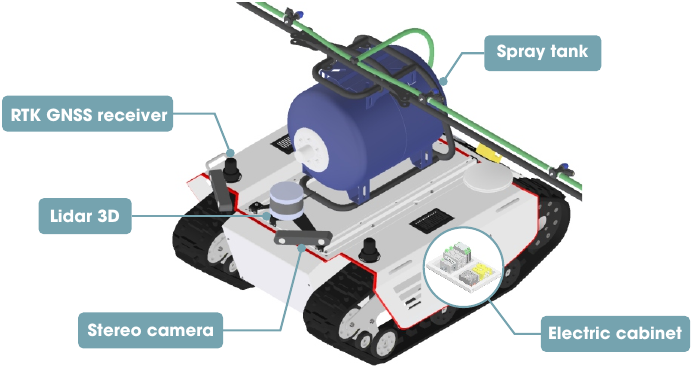}
\caption{}
\end{subfigure}
\caption{CAD drawing of the experimental robot: (a) Front view of the robot; (b) Side view of the robot; (c) Hardware components installed on the robot, comprising sensors, pesticide sprayer, and electrical cabinet.}
\label{fig:hardware}
\end{figure*}

The experimental robot is based on the Bunker Mini platform, manufactured by Agilex. It is designed with compact dimensions and utilizes a tracked movement system, enabling it to navigate through complex terrains, especially in agricultural environments. With dimensions measuring 660mm x 584mm x 600mm (length x width x height), as depicted in Fig. \ref{fig:hardware}. To identify crops, two ZED X stereo cameras are positioned at the front of the robot, enhancing its field of view. These cameras are equipped with a stable GMSL2 connection, Neural Depth Engine 2, and a high-performance IMU, ensuring rapid and precise image processing. The H-RTK Unicore UM982 (Dual Antenna) from Holybro is equipped with two antennas on the robot, facilitating angle determination without a magnetometer and generating yaw measurements of the moving baseline. This sensor interfaces with Holybro Pixhawk 6X as a communication board to transmit data to the main control computer (NVIDIA Jetson AGX Orin). Velodyne VLP-16 Lite, a lidar 3D sensor, is also installed on the robot to detect obstacles. These sensors are connected to the NVIDIA Jetson AGX Orin computer, which features a multi-core processor and a 2048-core NVIDIA Ampere architecture GPU with 64 Tensor Cores, making it suitable for mobile applications. We employ Holybro Pixhawk 6X as a driver connected to the Jetson AGX Orin to manage input and output signals. This includes the control of a pesticide sprayer tank with a capacity of 20 liters and the operation of buttons on the robot.
\subsection{Software Design}
The software system of the robot deployed on ROS2 Humble consists of four main components: crop row detection, spraying path planning, localization, and navigation. Initially, the YOLOv8 framework \cite{2024YOLOv8} is employed to identify trees in images captured by two cameras. Subsequently, the positions of these identified crops are converted into real-world distances relative to the coordinate frame set on the robot. A clustering algorithm is utilized to detect and recognize suitable clusters of crops based on distribution characteristics. These clusters are used to determine the spraying path where the robot can accurately spray onto the crop rows during movement. The localization system applies an extended Kalman filter as described in \cite{al2020low} to fuse sensor data and enhance system stability, including data from IMU, RTK-GNSS, and visual odometry from ZED X. Once successful crop row identification and robot localization through sensor fusion are achieved, a navigation algorithm is proposed to enable the robot to operate autonomously within the farm. These components are also organized into nodes for management within ROS2.
\section{Navigation Approach} \label{sec:Methodology}
This section introduces the path planning approach for finding a spraying path, which includes the steps of identification, clustering, and determination of the spraying path. Additionally, we propose a novel cost function that allows the robot to utilize information related to localization signals and crop detection for navigation, addressing issues arising from uneven crop allocation and GNSS signal noise under the canopy based on DWA. Furthermore, it assists the robot in obstacle avoidance during movement.
\subsection{Multi-Tree-Row Detection}
Detecting rows of crops is a crucial task in navigation, enabling robots to determine their relative positions in the environment. This allows the robot to make appropriate navigation decisions, especially in tasks such as pesticide spraying. In this process, maintaining a safe distance from the crops is essential to ensure that the pesticide is accurately delivered to the plants without causing harm to them.
\subsubsection{Tree recognition}
In order to accurately detect trees in various orchard environments, we customize the recognition model using the open-source YOLOv8 framework. This model is specifically designed to identify trees requiring spraying. We have collected a dataset comprising 500 images of such trees from the farm. Subsequently, the dataset is augmented threefold by adjusting brightness, shearing, cropping, and flipping to enhance the model's effectiveness. After training the model, we deploy it to identify objects in the field environment. The model is utilized for tree identification in field environments, providing the position of the object based on the pixel. These pixel coordinates are then converted to real-world coordinates relative to the coordinate system attached to the robot, denoted as $P=\left\{p_1,p_2,...,p_n\right\}$, where $n$ represents the total number of detected objects. Here, $p_i=[x_i,y_i]\in\mathbb{R}^2 $ with $i\in\left\{ 1,2,...,n \right\}$ denotes the relative position of the $i$th object with respect to the coordinate frame of the robot.
\subsubsection{Trees clustering}
In environments with multiple rows of trees, accurately identifying trees within the same row is essential for assisting robots in tasks such as harvesting or tending to crops. Previous research \cite{jiang2023navigation} has utilized the K-means method for clustering trees. However, a significant challenge when applying clustering algorithms in dynamic environments like agriculture is the structural changes in clusters as the robot moves. This variability could lead to misidentifying clusters and impact the robot's performance. Moreover, in orchards, the distribution of crops typically results in larger distances between rows compared to the distances between trees within the same row. This creates a distinct distribution characteristic that can be leveraged to enhance row clustering accuracy. In this study, we employ the DBSCAN algorithm to identify trees within the same row based on a pre-defined distance threshold, eliminating the need to specify the number of rows for clustering. By using the DBSCAN algorithm \cite{ester1996density}, we gather a set of clusters corresponding to the trees around the robot arranged from nearest to farthest, denoted as $G=\left\{G_1,G_2,...,G_m\right\}$, where $m\leq n$ represents the number of detected rows. Each $G_j=\left\{p_1,p_2,...,p_k\right\}$ denotes the coordinates of trees within the $j$th row, with $k$ trees identified.
\subsection{Spraying Path Planning}
The accuracy of spraying on crops can be influenced by various factors. However, planning the spraying path is considered a crucial task to achieve efficient herbicide or fertilizer spraying. Traditionally, this path is chosen based on the center position between two rows of crops. In the case where the robot detects only one row of crops, it can rely on that row and adjust the path by creating a fixed distance to accurately spray on the crops. This helps increase efficiency and ensures that every crop receives the necessary amount of herbicide or fertilizer. Previous studies \cite{le2020low,jiang2023navigation,winterhalter2021localization} have also proposed determining crop rows using the RANSAC algorithm to find the line equations that may pass through the positions of the crops, thereby determining the distances between the lines. However, due to uneven distribution and depending on the layout of the farm, interpolating lines for tracking may encounter limitations in complex working environments such as spline shards or layouts following perpendicular crop rows. Additionally, these interpolated straight lines may also have errors affecting the accuracy of spraying compared to direct connections between plants in the same row. Therefore, we use the B-spline equation to describe the connection between rows of plants in the same row.

B-splines are constructed as a sum of control points multiplied by basis functions. These basis functions, denoted as $S^{c}_t = \sum_{i=0}^{N} c_i B_{i,z}(t)$, are expressed as a linear combination, where $c_i$ represents the control points, $B_{i,z}$ denotes the basis functions, $N$ is the number of control points, $z$ indicates the spline order. The relationship between these parameters is defined by $N = q - z - 1$ with $q$ is the number of knot vectors. The basis functions are determined recursively using De Boor's algorithm within the intervals defined by the knot vector $U = [u_0, u_1, \ldots, u_q]$. The formulation of the basis functions varies with the spline order and is defined as follows:
\begin{align}
B_{i,0}(t) &= \begin{cases}
1 &  t\in[u_i,u_{i+1}) \\
0 & \text{otherwise}
\end{cases},
\end{align}
\begin{align}
B_{i,z}(t) =& \frac{t - u_i}{u_{i+z} - u_i} B_{i,z-1}(t)+ \frac{u_{i+z+1} - t}{u_{i+z+1} - u_{i+1}} B_{i+1,z-1}(t).
\end{align}

Two tree rows, $G_1$ and $G_2$, represent the left and right rows of trees next to the robot. The spraying path $H$ can be calculated as a set of points on the two curves of the two tree rows $H=\{h_1,h_2,...,h_M\}$, where $M$ represents the total number of points in the spraying path. Here, $h_i=[x_i,y_i]\in\mathbb{R}^2$ with $i\in\{1,2,...,M\}$.
\begin{align}
H = \frac{S_t^{G_1} + S_t^{G_2}}{2} .
\end{align}

In cases where the two tree rows $G_1$ and $G_2$ do not satisfy being on both sides of the robot, a path will be offset by a predefined distance $d$ based on the nearest row.
\begin{align}
H &=
S_t^{G_1} + d,
\end{align}
where the sign of the offset distance $d$ will depend on the side of the detected row.
\subsection{Navigating Fruit Orchards}
In an environment characterized by the uneven distribution of fruit trees, navigation can be impacted by challenges such as plant recognition and the reliability of GNSS signals when operating under tree canopies. Therefore, we propose employing DWA as a hybrid control method by integrating the strengths of both approaches to enable the robot to track its position in areas without crops and where GNSS signals are attenuated.
\subsubsection{Velocity sampling}
DWA operates within the velocity search space $[v, w]$, determining feasible robot movements in the workspace. The approach aims to reduce the state space by imposing dynamic limitations and utilizes an optimal function to maximize the velocity space, thereby achieving the defined objective function.

In the initial stage, a velocity space reachable by the robot within a given time period is defined while considering constraints to avoid collisions during movement. The set $V_a$ of admissible velocities is established according to the following criteria: 
\begin{align}
V_a=\left\{ (v,w)|v\leq\sqrt{2\text{dist}(v,w)\dot{ v}}, w\leq  \sqrt{2\text{dist}(v,w)\dot{ w}} \right\},
\end{align}
where $\text{dist}(v, w)$ denotes the distance to the nearest obstacles as well as tree positions. Here, $v$ and $w$ represent linear and angular velocities, while $\dot{v}$ and $\dot{w}$ represent their respective predetermined accelerations.

To further reduce the state space, the velocity search space $V_d$ is defined by constraining velocities of the robot within a time step $\Delta t$, and let $v_a, w_a$ be the actual velocity:
\begin{equation}
\begin{split}
V_d=\Big\{(v,w)|&v\in\left[v_a-\dot{v}\Delta t,v_a+\dot{v}\Delta t \right],\\
&w\in\left[w_a-\dot{w}\Delta t,w_a+\dot{w}\Delta t\right]\Big\},
\end{split}
\end{equation}
The dynamic window search space is obtained as the intersection of the restriction fields with $V_s$, the space of possible velocities:
\begin{align} \label{eq:V_r}
V_r=V_s\cap V_a\cap V_d.
\end{align}
\subsubsection{Objective function}
In the second stage, an objective function is formulated to maximize the velocity space $V_r$:
\begin{equation}\label{eq:optimziefc}
\begin{split}
G(v,w)=\alpha\text{ dist}&(v,w)+\beta\text{ heading}(v,w)\\
&+\gamma\text{ vel}(v,w)+\delta\text{ spraying}(v,w),
\end{split}
\end{equation}
where $\text{heading}(v, w)$ measures the angle of progress towards the goal position in the global reference path established when navigating via GNSS, and $\text{vel}(v, w)$ represents the robot speed facilitating rapid movement towards the goal. However, when navigating under tree canopies, the robot may not accurately determine its position, affecting the navigation process. Additionally, global reference paths are often established by humans and may not guarantee accurate distances between rows of trees. Therefore, a new optimal cost function $\text{spraying}(v,w)$ is proposed, which calculates optimal velocities towards the spraying path $H$.
\begin{equation}
 \text{spraying}(v,w)=\frac{1}{\sum_{i=0}^{M}\left \| h_i- o_i\right \|},
\end{equation}
where $o_i$ represents the $i$th point lying on the predicted path generated by DWA. The novel optimization function enables the robot to automatically select the appropriate path to follow. When the spraying path is not detected by the camera, the function $\text{spraying}(v,w)$ does not exist in the new optimization function; it will use the reference path for navigation instead. Conversely, when the robot detects rows of the crop to follow, this function will assist the robot in tracking along the crop rows, combining localization signals used for the $\text{heading}(v,w)$ cost function to facilitate rapid progress towards the suitable path. The weighting constants $\alpha$, $\beta$, $\gamma$, and $\delta$ are utilized to balance the contributions of each term in the objective function. In this study, we use the largest weighting constant, $\delta$, to prioritize crop row following paths.

In this paper, we set the simulation parameters to $\alpha = 0.025$, $\beta = 0.5$, $\gamma = 1.0$, and $\delta = 0.9$ for stability and efficiency. For the experiments, we adjusted the parameters to $\alpha = 0.02$, $\beta = 0.1$, $\gamma = 1.0$, and $\delta = 0.09$ to optimize performance in real-world conditions.
\section{Experimental Evaluation} \label{sec:Results}
The experiments designed to demonstrate the autonomous navigation capability of the proposed method in an unevenly distributed fruit orchard support the claim: navigating when GNSS signals are affected and crops are not detected in some locations; following rows of trees with different complex structures; identifying multiple rows of trees and spraying path planning to minimize inaccurate spraying onto crops.
\subsection{Experimental Setup}
\begin{figure}[t]
\centering
\centerline{\includegraphics[scale=0.265,page=1]{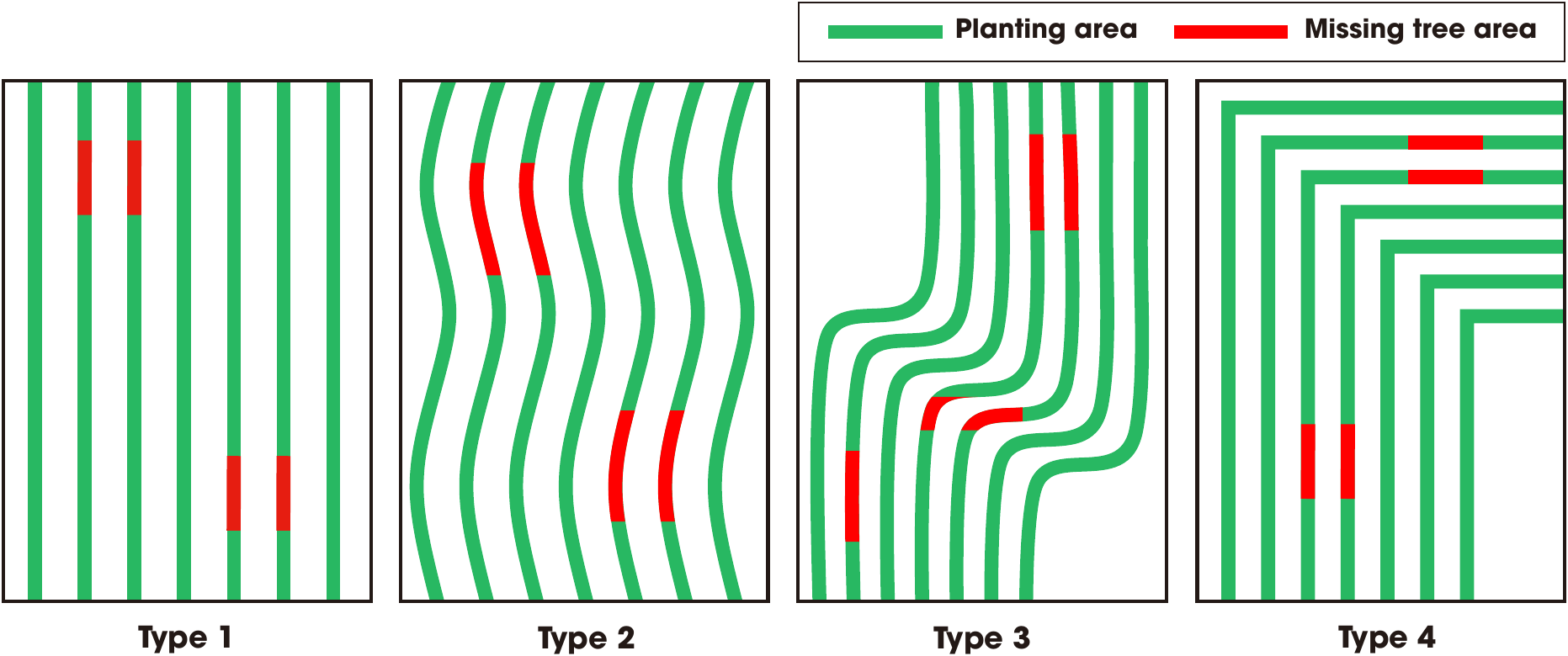}}
\caption{The type of field structures utilized in the experiments. Type 1 with parallel tree rows; Type 2 with spline curves; Type 3 with straight lines and curves; and Type 4 in an L-shape. Missing tree areas in each environment were marked by red lines.}
\label{fig:Fields}
\end{figure}
\begin{table}[t]
\begin{center}
\begin{tabular}{||M{1.1cm}||M{0.9cm}|M{0.8cm}|M{0.8cm}|M{0.8cm}|M{0.8cm}||} 
 \hline
\multicolumn{6}{||c||}{\textbf{Row-following navigation}} \\
 \hline\hline
\textbf{Metrics} & \textbf{Method} & \textbf{Type 1} & \textbf{Type 2} & \textbf{Type 3} & \textbf{Type 4} \\
 \hline\hline
\multirow{3}{=}{\centering\textbf{Success rate}} & Proposed &1.0 &1.0 &1.0 &1.0\\
& \cite{gasparino2023cropnav} & 1.0& 1.0& 0.92 &-\\
& \cite{jiang2023navigation} & 1.0& 1.0& 0.78 &-\\
 \hline
\multirow{3}{=}{\centering\textbf{Avg. error (m)}} & Proposed &0.02 &0.05 &0.08 &0.15\\
& \cite{gasparino2023cropnav} & 0.03& 0.06& 0.16 &-\\
& \cite{jiang2023navigation} & 0.03& 0.09& 0.23 &-\\
 \hline
\addlinespace\addlinespace
\hline
\multicolumn{6}{||c||}{\textbf{Hybrid navigation}} \\
 \hline\hline
\textbf{Metrics} & \textbf{Method} & \textbf{Type 1} & \textbf{Type 2} & \textbf{Type 3} & \textbf{Type 4} \\
 \hline\hline
\multirow{3}{=}{\centering\textbf{Success rate}} & Proposed &1.0 &1.0 &1.0 &1.0\\
& \cite{gasparino2023cropnav} & 1.0 & 1.0 & 0.82 & -\\
& \cite{jiang2023navigation} & - & - & - & -\\
 \hline
\multirow{3}{=}{\centering\textbf{Avg. error (m)}} & Proposed &0.02 &0.06 &0.09 &0.16\\
& \cite{gasparino2023cropnav} & 0.09& 0.13& 0.37 &-\\
& \cite{jiang2023navigation} & -& -& - &-\\
 \hline
\end{tabular}
\caption{The performance of the proposed approach is compared with \cite{gasparino2023cropnav} and \cite{jiang2023navigation}.}
\label{tab:compare}
\end{center}
\end{table}
In order to verify the capability and stability of the proposed method, experiments are conducted in both simulated and real-world environments. Reconstructing the positions and arrangements of trees in a real-world setting for evaluating the proposed method is unfeasible. Therefore, experimental fields are constructed in the Gazebo simulation environment with various arrangements of trees to create diverse challenges, as described in Fig. \ref{fig:Fields}. These environments include long parallel rows of trees, spline curves, combinations of straight lines and curves, and L-shaped layouts. Trees are arranged along the green trajectory with an average distance between trees ranging from 3 m to 4 m to simulate real-world tree planting. These four environments are utilized in two evaluation experiments. The first experiment utilizes the tree arrangements depicted, excluding areas with missing trees, to assess navigation capability within complex structured orchards without the need for GNSS signals. In the second experiment, several trees are removed from designated areas represented by red regions, simulating unevenly planted areas, to evaluate navigation ability when crop identification is not possible. The performance of the proposed method is also compared with studies \cite{gasparino2023cropnav,jiang2023navigation} in two scenarios to highlight its autonomous navigation capabilities. After successfully verifying the navigation capability, field tests are conducted on a farm to ensure real-world navigation performance.
\subsection{Navigation Evaluation}
In the first experiment, we evaluate the capability of navigating crop rows without global positioning signals in four designed environments, excluding crop shortages. Row-following navigation is assessed over 50 trials, with success rate and average distance error to the spraying path shown in Table \ref{tab:compare}. The results demonstrate that our method outperforms \cite{gasparino2023cropnav,jiang2023navigation} in both metrics. Notably, our method achieves a 100\% success rate in the complex environments (type 3 and type 4), where other methods perform poorly or fail entirely. Additionally, our method shows a more accurate average distance error to the spraying path, attributed to better crop group identification and path planning.
\begin{figure}[t]
\centering
\centerline{\includegraphics[scale=0.31,page=1]{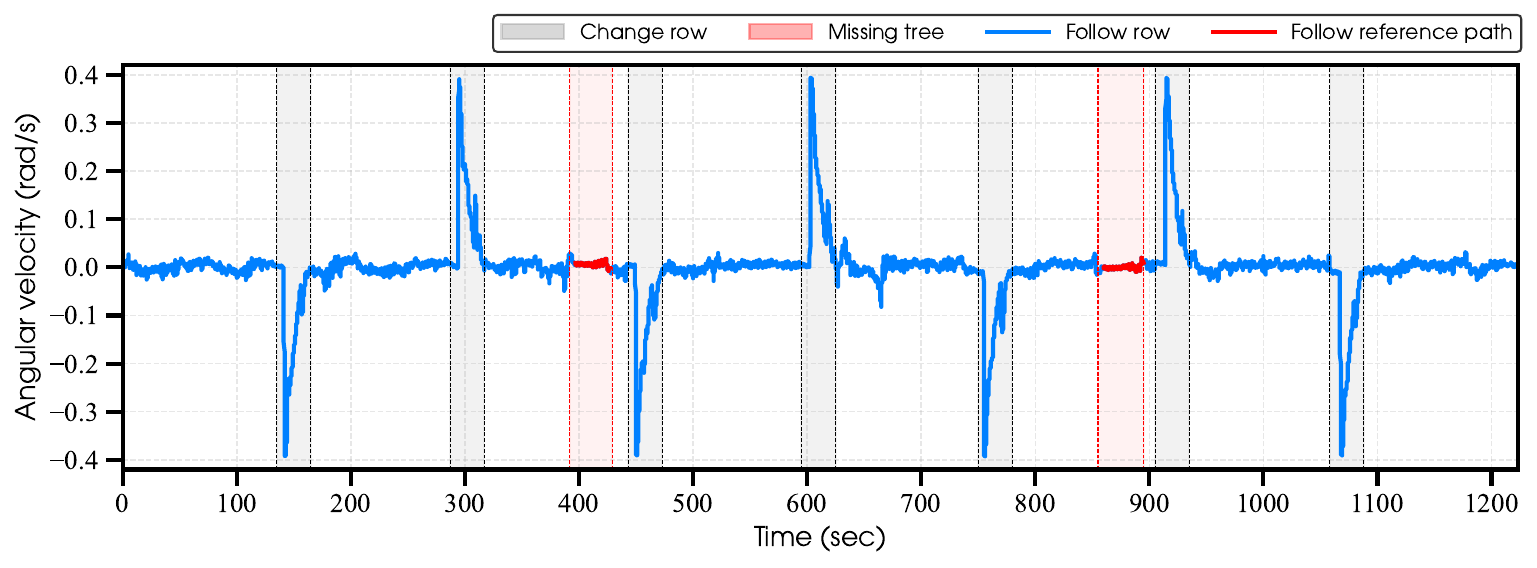}}
\caption{The angular velocity of the robot in the second experiment with type 1.}
\label{fig:ang_1}
\end{figure}
\begin{figure}[t]
\centering
\centerline{\includegraphics[scale=0.31,page=1]{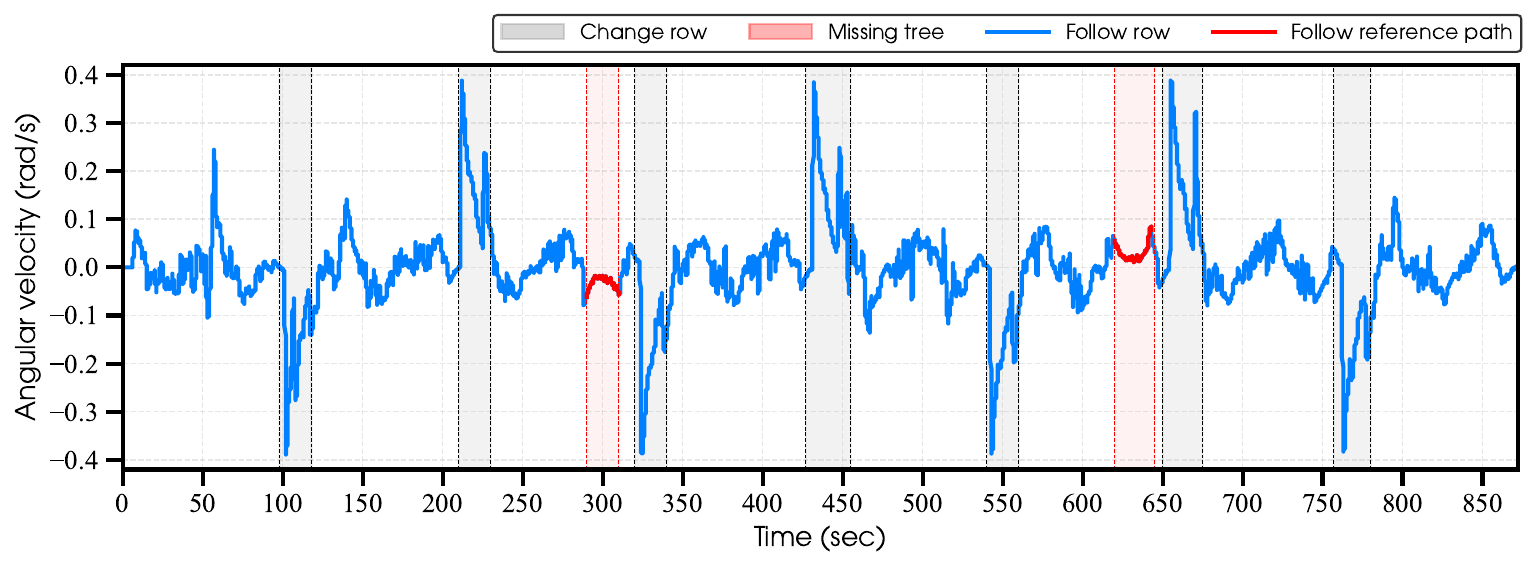}}
\caption{The angular velocity of the robot in the second experiment with type 2.}
\label{fig:ang_2}
\end{figure}

\begin{figure}[t]
\centering
\centerline{\includegraphics[scale=0.31,page=1]{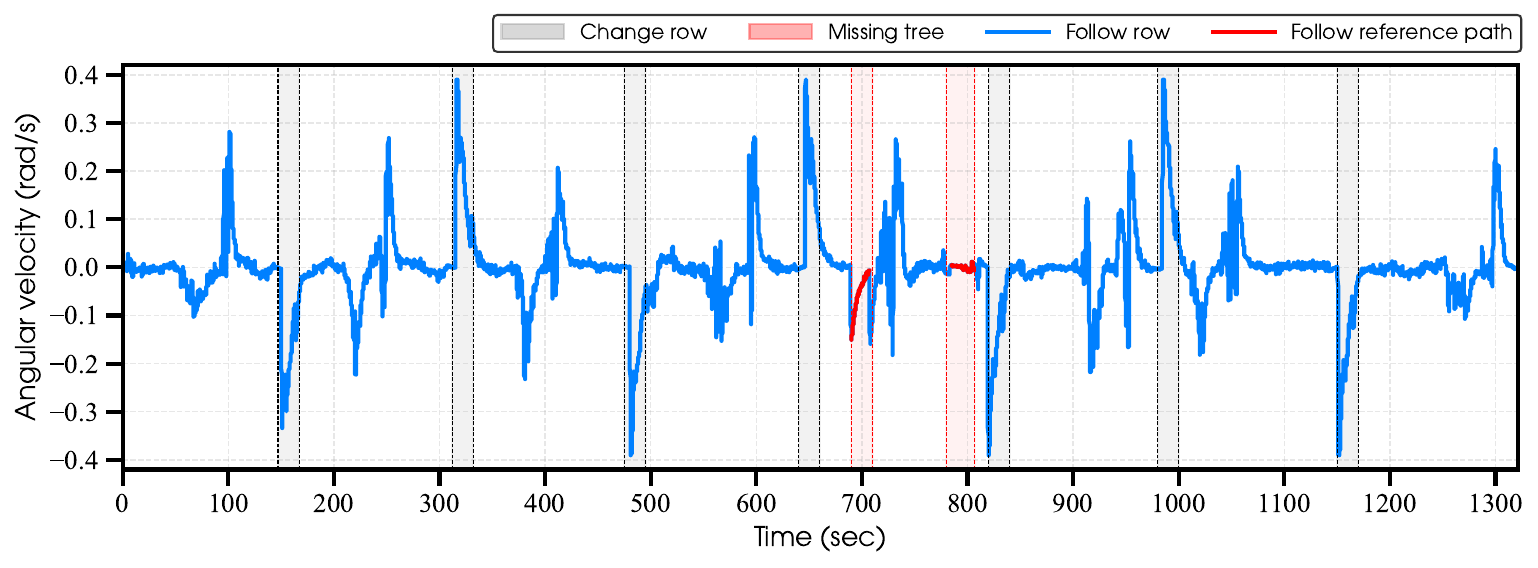}}
\caption{The angular velocity of the robot in the second experiment with type 3.}
\label{fig:ang_3}
\end{figure}

\begin{figure}[t]
\centering
\centerline{\includegraphics[scale=0.31,page=1]{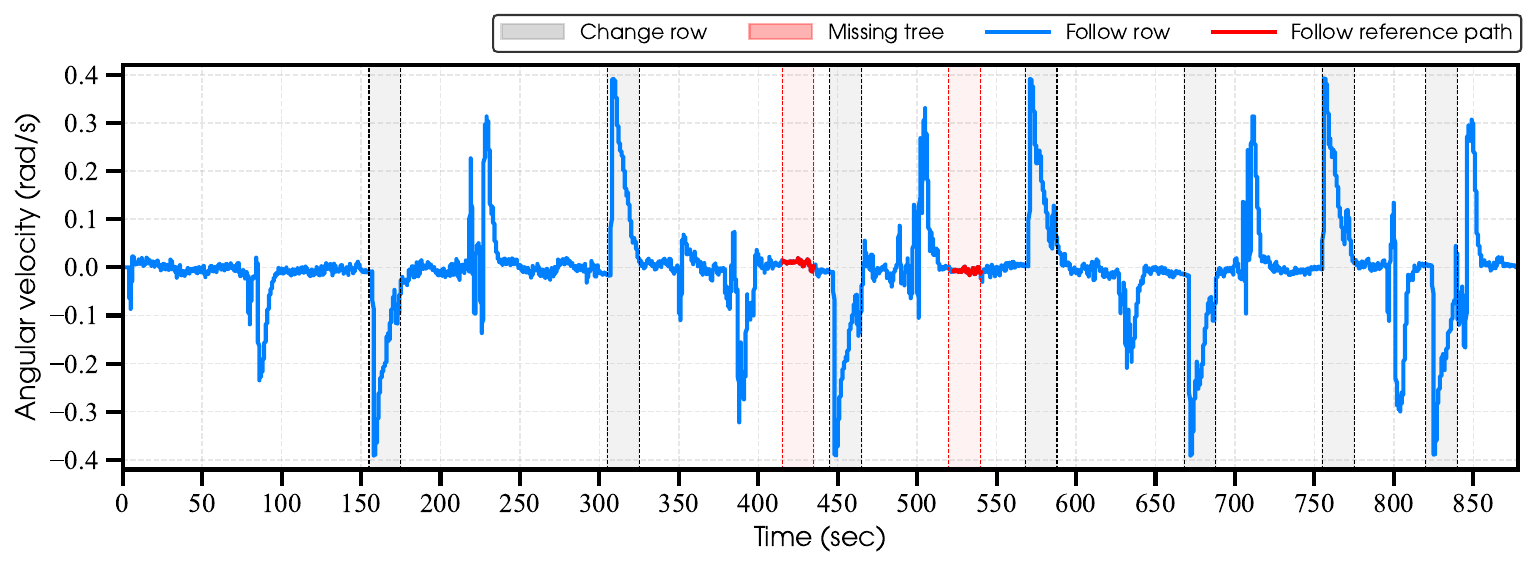}}
\caption{The angular velocity of the robot in the second experiment with type 4.}
\label{fig:ang_4}
\end{figure}

In the second experiment, we evaluate the navigation capability in environments where trees are unevenly distributed, with some areas missing trees across four designed environments. The angular velocity of movement in each field is described in Figs. \ref{fig:ang_1}, \ref{fig:ang_2}, \ref{fig:ang_3}, and \ref{fig:ang_4}, corresponding to type 1 through 4, respectively. The results demonstrate that in locations with missing trees and available GNSS signals, the robot can utilize reference paths for navigation. The results also show that the angular velocity of the robot is lower when following reference paths, indicating that the proposed controller can quickly follow the reference trajectory. Conversely, when operating in environments with unevenly distributed trees, the robot needs to find appropriate paths for accurate spraying, resulting in significant fluctuations in angular velocity, particularly in types 2, 3, and 4. However, these fluctuations in angular velocity are smaller than those observed when transitioning between rows. Moreover, the experiment demonstrated higher success rates and greater accuracy in maintaining distance to the spraying path compared to other studies, as shown in Table \ref{tab:compare} on hybrid navigation. In this experiment, the method in \cite{jiang2023navigation} could not complete the evaluation, as its navigation relies heavily on tree rows, making the robot unable to operate in tree-deficient areas. The proposed method also demonstrates flexibility when transitioning between tracking tree rows and operating in environments with missing trees. Unlike \cite{gasparino2023cropnav}, which requires a time-consuming error propagation phase for switching between row-following control and path tracking, our method does not need such switching or error prediction.
\subsection{Experiment in Real Environment}
\begin{figure}[!h]
\centering
\centerline{\includegraphics[scale=0.35,page=1]{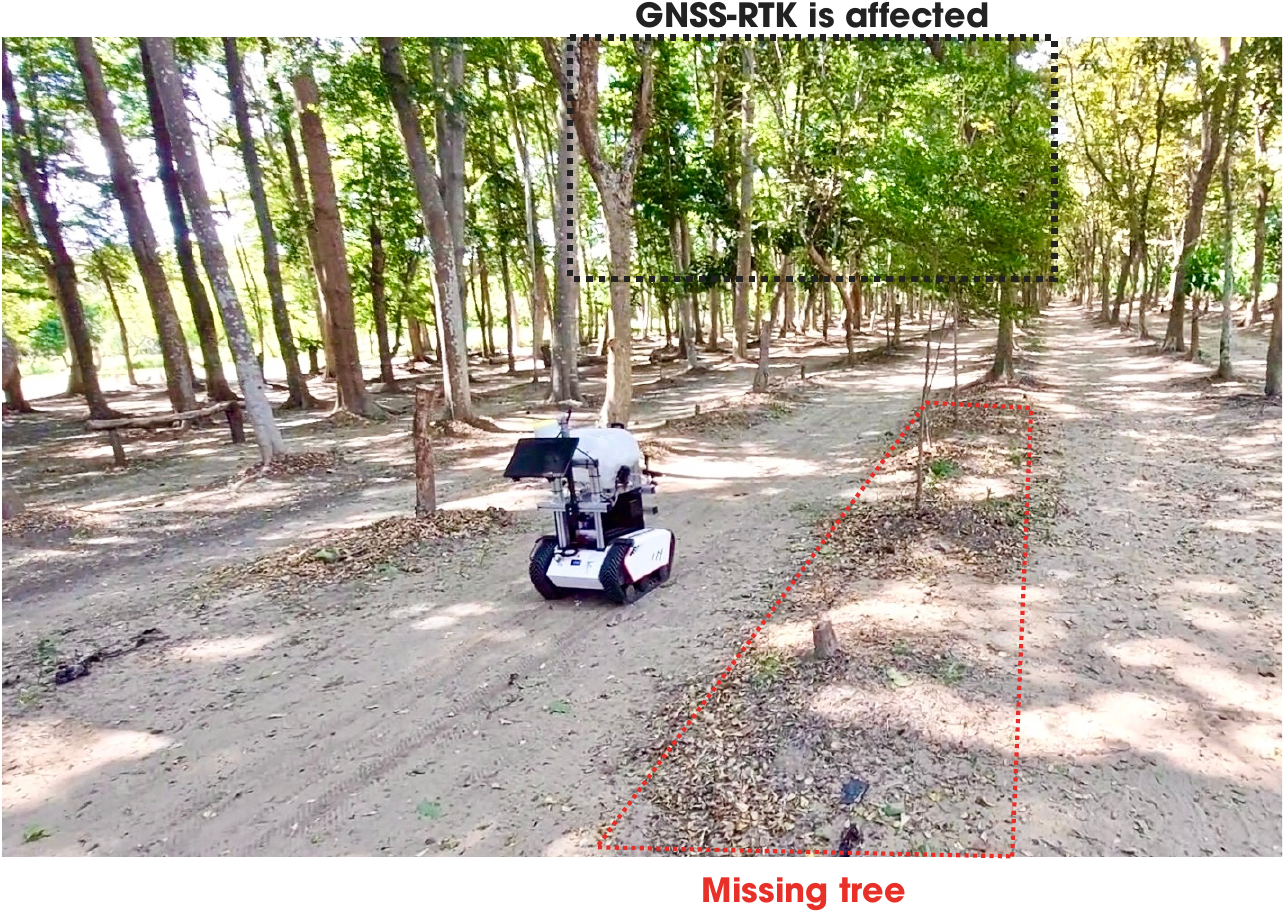}}
\caption{Experiments with robots on real farms involve areas with sparse tree cover, affecting GNSS-RTK signals under the canopy.}
\label{fig:robot_real}
\end{figure}
\begin{figure}[!h]
\centering
\centerline{\includegraphics[scale=0.31,page=1]{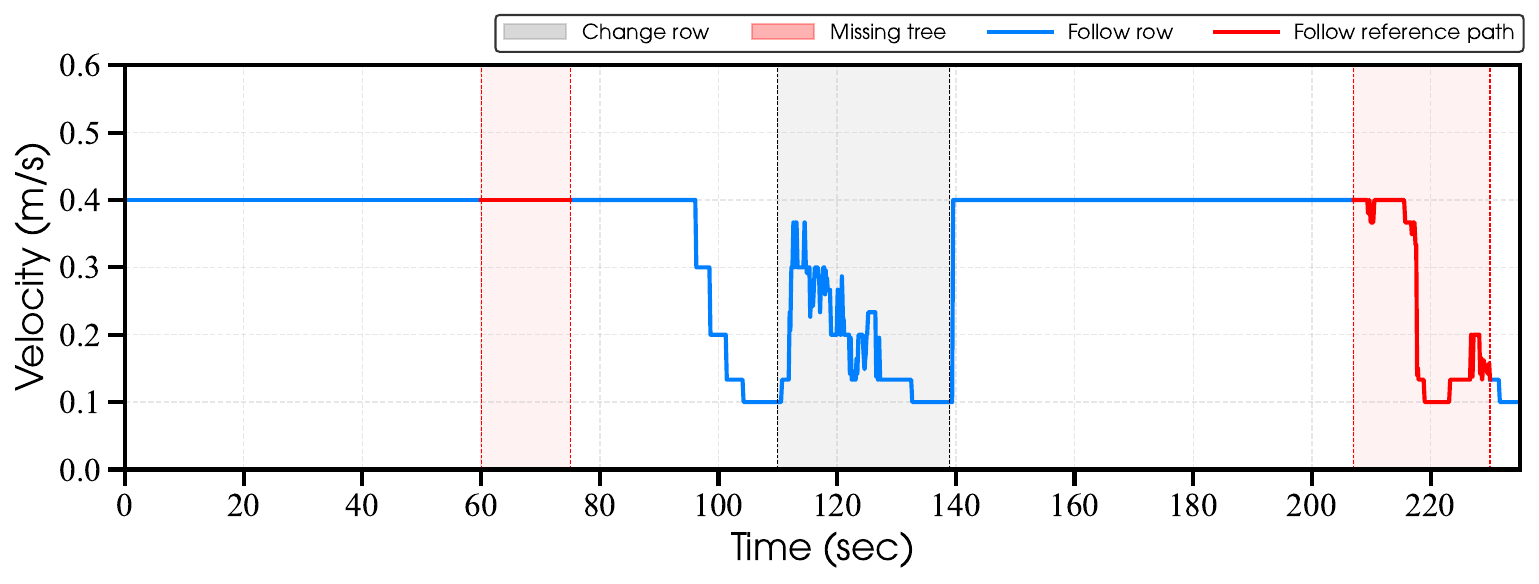}}
\caption{The linear velocity of the robot in the real farm.}
\label{fig:Forest_both_vel_cmd_vel}
\end{figure}
\begin{figure}[!h]
\centering
\centerline{\includegraphics[scale=0.31,page=1]{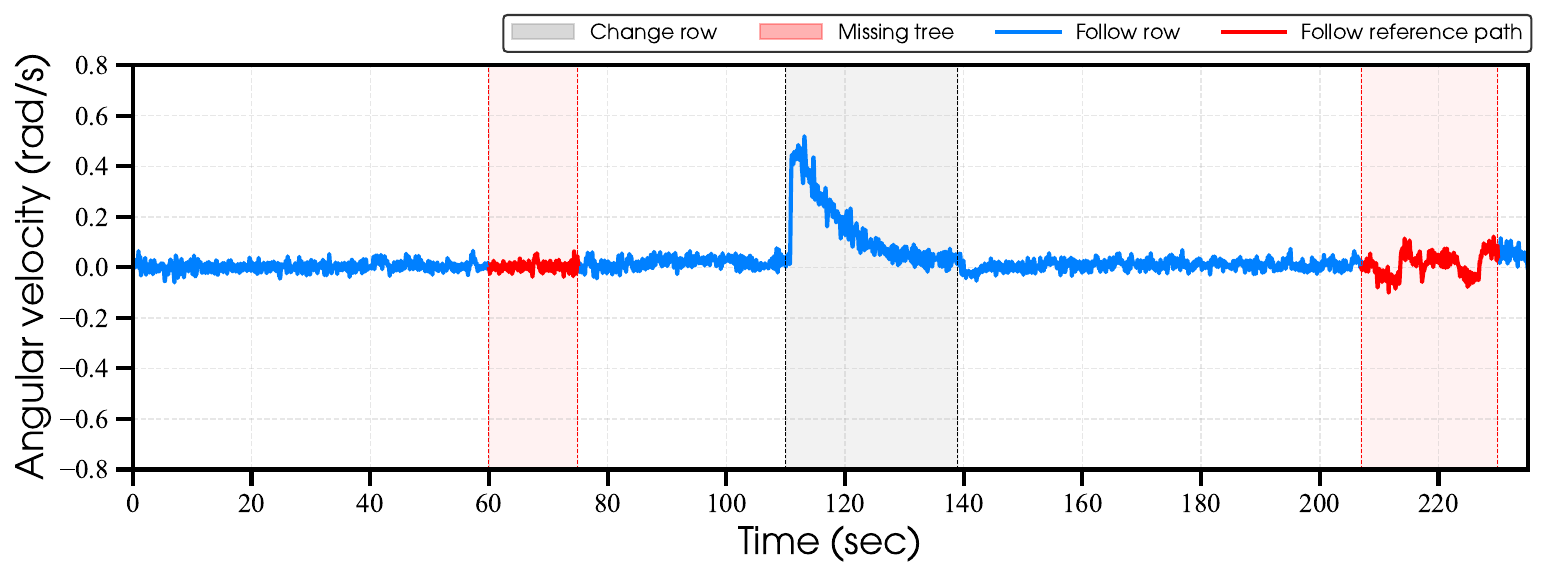}}
\caption{The angular velocity of the robot in the real farm.}
\label{fig:Forest_both_ang_vel_cmd_vel}
\end{figure}
In this experiment, we demonstrate the proposed navigation system in a real fruit orchard, structured as described in type 1 of Fig. \ref{fig:Fields}. The experimental environment consists of two rows of trees with unevenly distributed tree positions, tree canopies affecting GNSS signals, and some missing tree positions, as shown in Fig. \ref{fig:robot_real}. Initially, the robot moves approximately 40 meters between the rows and then changes direction to the adjacent row, traveling about 30 meters along the next row. The linear and angular velocities of the robot's movement are described in Fig. \ref{fig:Forest_both_vel_cmd_vel} and Fig. \ref{fig:Forest_both_ang_vel_cmd_vel}, respectively. The results show the robot does not change direction at the positions with missing trees and maintains stability in both linear and angular velocities, similar to the simulation data. Additionally, the robot operates stably even when the GNSS-RTK signal is affected.
\section{Conclusion} \label{sec:Conclusion}
In this study, we introduced a novel approach to autonomously guide a pesticide-spraying robot in fruit orchards. This method enables the robot to operate effectively even when the RTK-GNSS signal is disrupted under tree canopies and in locations with uneven distribution of crops, leading to difficulties in crop detection for navigation. We utilized two cameras and the open-source YOLOV8 algorithm to identify crops, thereby planning the pesticide spraying path. Additionally, we developed a DWA-based control system with a new cost function, allowing the robot to track crop rows without relying on reference paths. Moreover, the robot can navigate based on reference paths in environments with crop undersupply without switching control systems like other methods. We conducted experiments and evaluated our approach in two different scenarios, both in simulated and real-world orchard environments. The results demonstrated that our method is a promising solution for stable autonomous navigation in fruit orchards with uneven crop distribution and varying layouts compared to other methods. Future work encompasses the ability to autonomously avoid obstacles while still keeping the allowed moving area for the robot to spray pesticides onto the crops and experiment on more complex environments.
\bibliographystyle{IEEEtran}
\bibliography{reference.bib}
\end{document}